\documentclass{article}
\usepackage[dblblindworkshop,final]{neurips_2026}
\workshoptitle{Transitioning from Pre-Training to Post-Training}

\usepackage[utf8]{inputenc}
\usepackage[T1]{fontenc}
\usepackage[hidelinks]{hyperref}
\usepackage{url}
\usepackage{booktabs}
\usepackage{multirow}
\usepackage{array}
\usepackage{amsfonts,amsmath}
\usepackage{nicefrac}
\usepackage{microtype}
\usepackage{graphicx}
\usepackage{xcolor}
\usepackage{wrapfig}
\usepackage{tikz}
\usetikzlibrary{arrows.meta,positioning}

\newcommand{\meas}[1]{#1}
\newcommand{\dsname}{\textsc{Trajector-SWE-20K}}

\newcommand{\CITEAGENTS}{\citep{yang2024sweagent,wang2024openhands,pan2024swegym}}

\title{Actions Without Reasons:\\Filling the Reasoning Gap in a Large-Scale\\Public Dataset of Real Coding-Agent Trajectories}

\author{%
  Qin Wang\\
  PublicAI\\
  \texttt{steven@publicai.io}
  \And
  Afsoun Owji\\
  PublicAI\\
  \texttt{afsoun@publicai.io}
  \AND
  Hang Yin\\
  Phala Cloud\\
  \texttt{hangyin@phala.network}
  \And
  Guangyi Liu\\
  IFM, MBZUAI\\
  \texttt{guangyi.liu@mbzuai.ac.ae}
}

\begin{document}
\maketitle

\begin{abstract}
Trajectories collected from deployed coding agents record many actions but little of the
reasoning behind them. In a dataset of \meas{20{,}000} sessions and \meas{775K} assistant
turns, we observe only \meas{17.6} non-empty reasoning blocks per 100 turns, i.e., more
than \meas{82\%} of assistant turns carry no reasoning supervision. In this paper, we
study whether the missing reasoning can be synthesized from the recorded actions.
Specifically, we propose an action-grounded synthesis method in which a writer model is
shown the context and the \emph{kind} of the next action (e.g., reading a file) but not
its arguments, and several candidate rationales are generated for each position. The
candidate under which a frozen student model assigns the highest log-probability to the
true action is retained, where candidates are compared only within the same position.
Moreover, we show that filtering rationales with a fixed threshold on this score strongly
favors hindsight: \meas{49.6\%} of the rationales written with the action visible pass the
threshold, compared with \meas{1.6\%} of those written without it. In matched-budget
training of a 7B student, keeping the native reasoning lowers held-out real-thinking
perplexity by \meas{18.4\%}, and adding synthesized reasoning at empty positions improves
held-out action log-probability by \meas{3.9\%} on average across seed pairs, which
exceeds the seed variation. It is worth noting that both metrics are proxies: no
downstream benchmark was run, and the selection step was not tested in isolation.
Finally, we release \dsname{}, a public dataset of \meas{20{,}000} consented sessions
that have been redacted, credential-screened, decontaminated, and deduplicated.\footnote{ Dataset:
\url{https://huggingface.co/datasets/publicai-dev/Trajector-SWE-20K}\\
Code: \url{https://github.com/PublicAI01/action-grounded-reasoning}}
\end{abstract}

\section{Introduction}
\label{sec:intro}

Coding agents are now widely deployed, and the trajectories they produce have become a
natural source of training data for software engineering tasks \CITEAGENTS{}. As the focus of model training shifts from pre-training to post-training, such
data exerts a growing influence on how models learn to act. However, one property of these
trajectories has received little attention, namely how much reasoning they contain. In
\dsname{} (\S\ref{sec:dataset}), we count \meas{17.6} non-empty thinking blocks per 100
assistant turns over \meas{775K} turns. For the remaining \meas{82\%} of turns, the data
records what the agent did but not why it did so. This reasoning cannot be recovered
afterwards, since the full reasoning chains are retained on the provider's servers and
recent models return only a summary. Therefore, if reasoning supervision is desired at
these positions, it has to be synthesized. A synthesized rationale should be consistent
with the action that was actually taken, and it should rely only on the information that
was available before that action.

The main difficulty is that the action is already known when the rationale is written. A
writer that sees the action can mention the file or the command it contains, and the
resulting rationale then relies on information that the agent did not have at that point.
STaR \citep{zelikman2022star} suffers from the same issue in its rationalization step,
where the answer is given as a hint, but to our knowledge the size of this effect has not
been measured. We measure it on real trajectories and find that filtering rationales by
whether they raise the probability of the true action passes hindsight rationales about
thirty times as often as honest ones (\S\ref{sec:hindsight}). Motivated by this
observation, we do not rely on filtering. Instead, we restrict what the writer can see,
i.e., it is told the kind of the action but not its arguments. Under this restriction,
\meas{1.0\%} of the candidates contain a literal leak.

Our contributions can be summarized as follows:
\begin{itemize}\itemsep1pt\parskip0pt
\item We release \dsname{}, an open dataset of \meas{20{,}000} consented coding-agent
  sessions with full transcripts, and report its reasoning density (\S\ref{sec:dataset}).
\item We propose an action-grounded synthesis method in which the writer is given the
  kind of the action but not its arguments, and candidates are selected within each
  position by a frozen student (\S\ref{sec:method}).
\item We show that filtering by action probability is strongly biased toward hindsight
  (\S\ref{sec:hindsight}), and we compare training arms that differ only in the reasoning
  they carry (\S\ref{sec:exp}).
\end{itemize}

\section{Related Work}
\label{sec:related}

A common approach to training coding agents is to collect or distill trajectories and
fine-tune on them \citep{pan2024swegym,scaleswe2026,orchard2026}. These works utilize the
trajectories as they are, whereas we measure how much reasoning they contain
(\S\ref{sec:dataset}) and attempt to supply the missing part. Another line of work
synthesizes new \emph{tasks} by modifying or mining repositories
\citep{yang2025swesmith,swebenchpp2025,swenext2026,badertdinov2025swerebench}, usually in
the SWE-bench format \citep{jimenez2024swebench}. Such work is complementary to ours, since
we add reasoning to the tasks that real users brought.

STaR \citep{zelikman2022star} retains rationales that lead to the correct answer and, when
the model fails, generates a rationale with the answer given as a hint. Quiet-STaR
\citep{zelikman2024quietstar} trains thoughts that help to predict the following text,
without access to an answer. The closest work to ours is Context-CoT
\citep{jin2026contextcot}, which synthesizes reasoning for long-context QA. Its authors
observe that a teacher shown the answer writes post-hoc rationalizations, that training on
them hurts, and that hiding the answer from the teacher avoids the problem. In our setting,
however, the recorded action is the only signal that ties a rationale to the trajectory,
so it cannot be hidden completely. We therefore give the writer a coarse version of the
action (\S\ref{sec:method}), and we measure how strongly a filter based on the action is
affected by hindsight (\S\ref{sec:hindsight}).

SWE-chat \citep{baumann2026swechat} contains \meas{6{,}000} sessions collected from logs
that users pushed to public branches. In contrast, our data comes from contributors who
accepted an authorization that explicitly covers publication (Appendix~\ref{app:consent}),
so it includes sessions that were never public. WildChat \citep{zhao2024wildchat} collects
real chat interactions, and later work pairs such prompts with synthetic responses
\citep{feuer2025wildchat50m} or distills supervision from real conversations
\citep{buening2026selfdistill}. Chat data, however, has no recorded next step against which
a synthesized response can be checked. A trajectory records the next action, which makes a
mechanical check possible and is also the source of the hindsight problem.

\section{The \dsname{} Dataset}
\label{sec:dataset}

\paragraph{Composition.}
\dsname{} consists of \meas{20{,}000} real coding-agent sessions, about \meas{0.89B}
tokens of released text (estimated from characters; Appendix~\ref{app:datasheet}). The
sessions were contributed by developers who accepted an authorization that lists public
release among the permitted uses and states that no contributor identity will be published
(Appendix~\ref{app:consent}); they are released under ODC-BY after redaction. Each session
is a complete interaction, including the system prompt, the tool definitions, and all user
messages, assistant messages, tool calls, and tool results, and the sessions originate from
six model generations (Appendix~\ref{app:datasheet}). The released sessions are about
\meas{23\%} of a larger collection of roughly \meas{88K} consented sessions. The remaining
sessions have not completed the same redaction and audit process, and access to them is by
application. To our knowledge, \dsname{} is the
largest public dataset of real coding-agent sessions with full transcripts. It has
\meas{3.3}$\times$ as many sessions as SWE-chat \citep{baumann2026swechat} and contains
\meas{136K} non-empty native reasoning blocks, whereas SWE-chat provides reasoning traces
for \meas{200} sessions.

\paragraph{Reasoning density.}
The dataset has \meas{775K} assistant turns and \meas{168K} thinking blocks. Among
these blocks, \meas{18.8\%} are empty, which leaves \meas{17.6} non-empty blocks per 100
turns. Over the whole release, \meas{37\%} of sessions contain no non-empty thinking
block. Moreover, the empty rate depends on the position of the turn: it is \meas{16.3\%}
at the final turn and \meas{21.4\%} at earlier turns, although the dependence is not monotonic
(Appendix~\ref{app:empty}).

\paragraph{Processing.}
Credentials and contact details are redacted, and usernames in home-directory paths are
replaced by consistent pseudonyms that preserve the directory structure. Sessions that touch benchmark repositories are excluded, one session is kept per
near-duplicate cluster, and sessions flagged by a credential screen are removed as a
whole (Appendix~\ref{app:datasheet}).

\section{Method}
\label{sec:method}

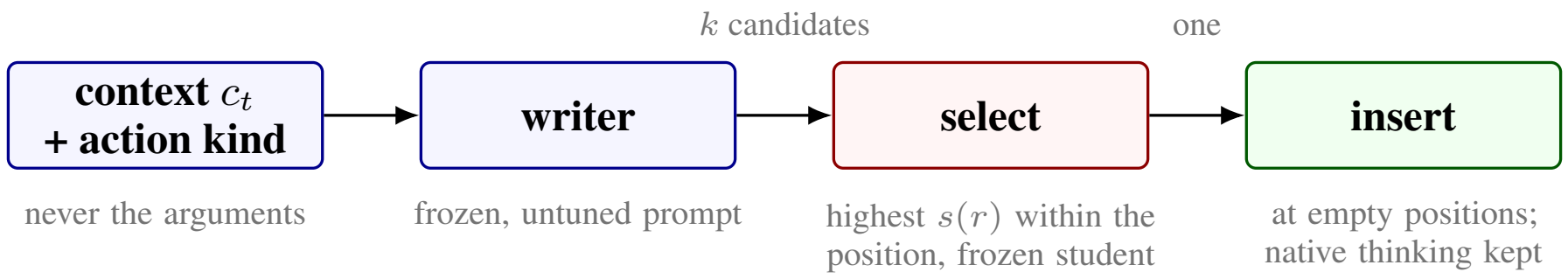
\begin{figure}[h]
\centering
\resizebox{0.88\linewidth}{!}{%
\begin{tikzpicture}[
  box/.style={draw, rounded corners=2pt, line width=0.6pt, align=center,
              font=\small\bfseries, minimum height=2.2em, minimum width=2.3cm,
              inner xsep=5pt, inner ysep=3pt},
  sub/.style={font=\scriptsize, text=black!55, align=center, anchor=north,
              yshift=-3pt, text width=2.6cm},
  lab/.style={font=\scriptsize, text=black!55, anchor=south, yshift=13pt},
  arr/.style={-{Latex[length=5pt,width=4pt]}, line width=0.6pt},
  node distance=0pt and 7mm]
\node[box, fill=blue!4,  draw=blue!55!black]  (ctx)  {context $c_t$\\+ action kind};
\node[box, fill=blue!4,  draw=blue!55!black,  right=of ctx]  (wr)   {writer};
\node[box, fill=red!4,   draw=red!55!black,   right=of wr]   (sel)  {select};
\node[box, fill=green!6, draw=green!35!black, right=of sel]  (ins)  {insert};
\draw[arr] (ctx) -- (wr);
\draw[arr] (wr)  -- node[lab] {$k$ candidates} (sel);
\draw[arr] (sel) -- node[lab] {one} (ins);
\node[sub] at (ctx.south)  {never the arguments};
\node[sub] at (wr.south)   {frozen, untuned prompt};
\node[sub] at (sel.south)  {highest $s(r)$ within the position, frozen student};
\node[sub] at (ins.south)  {at empty positions; native thinking kept};
\end{tikzpicture}}
\caption{Overview of the proposed pipeline. Candidates are written from the context and the
\emph{kind} of the action, and the one with the highest $s(r)$ under the frozen student is
inserted.}
\label{fig:pipeline}
\vspace{-0.45em}
\end{figure}

We write a trajectory as a sequence of steps $(c_t, a_t)$, where $c_t$ denotes everything
visible before step $t$, including the request, earlier actions, and tool outputs, and
$a_t$ denotes the action taken at step $t$. For positions without reasoning, we aim to
synthesize a rationale $r_t$ with two properties. The first is \emph{sufficiency}: given
$r_t$, the action $a_t$ should be a likely next step, which we measure by
$s(r_t) = \log P(a_t \mid c_t, r_t) - \log P(a_t \mid c_t)$ under a frozen student model.
The second is \emph{derivability}: $r_t$ should follow from $c_t$ and should not exploit
information that becomes available only once $a_t$ is known. These two properties are in
tension, since the rationale with the highest sufficiency is the one that states the
target of the action. Therefore, instead of filtering the output of the writer, we
restrict its input (Figure~\ref{fig:pipeline}). The method takes only $c_t$ and $a_t$ as
input, so it is also applicable to sessions that have no thinking blocks at all.

\paragraph{Coarse conditioning.}
The writer receives $c_t$ and the \emph{kind} of $a_t$, e.g., reading a file, running a
command, or editing a file, but not the arguments. The kind is included because
rationales written with no information about the action usually lower the probability of
the action that was taken, and the arguments are excluded because a writer that sees them
tends to copy them into the rationale. Both effects are quantified in
\S\ref{sec:hindsight}. To detect leaks, we search for entities (file paths,
identifiers, or line numbers) that appear in the rationale and in $a_t$ but not in $c_t$.
On a calibration sample of \meas{400} positions, \meas{25} of \meas{2{,}400} candidates
contain such an entity, i.e., a leak rate of \meas{1.0\%}, and these \meas{25} candidates
are discarded. As a reference point, the same check flags \meas{28.2\%} of the \meas{124}
checkable rationales produced by a different writer that was shown the full action
(\S\ref{sec:hindsight}).

\paragraph{Selection within a position.}
Several candidates are generated for each position, and the one with the highest $s(r)$
under the frozen student is inserted. Candidates are compared only with the other
candidates at the same position, and no absolute threshold is applied, since
\S\ref{sec:hindsight} shows that a threshold mainly reflects how a rationale was written.
All candidates at the same position are written under the same condition, so comparing
them with each other avoids this problem. The writer prompt is given in
Appendix~\ref{app:prompts}; it was not tuned, and all main arms share the same prompt.

\section{Sufficiency Filtering Prefers Hindsight}
\label{sec:hindsight}

\begin{figure}[t]
\centering
\vspace{-0.5em}
\includegraphics[width=\linewidth]{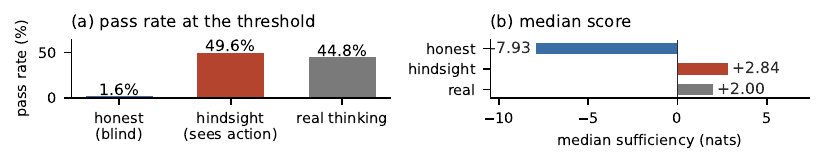}
\caption{Pass rates at a threshold of \meas{3.0} nats (a) and median scores (b) for honest
(blind) rationales, hindsight rationales, and real thinking, on \meas{250} positions.}
\label{fig:hindsight}
\vspace{-0.45em}
\end{figure}

To measure the effect of hindsight, we generate two rationales for each of \meas{250}
positions with the same writer. One is written without seeing the action, and the other
is written with the action shown, using a prompt that asks the writer to name specific
objects. The model, temperature, position, and context are identical in both cases. The
writer in this experiment is the 7B student model run locally, rather than the API model
used in \S\ref{sec:exp}. With a threshold of $s(r) \ge \meas{3.0}$ nats, \meas{49.6\%} of
the hindsight rationales pass, compared with \meas{1.6\%} of the honest ones
(Figure~\ref{fig:hindsight}), a ratio of about thirty. That a rationale naming the action
raises its probability is expected; our contribution is the size of the effect.

As an illustration (translated from Chinese, project name removed), consider a position
at which the agent has just updated the README and is about to write
\texttt{docs/API.md}. Without the action, the writer states that
\texttt{docs/API.md} should be written next, covering the request and response format of
each endpoint (\meas{$-5.43$} nats). Given only the kind, it writes much the same
(\meas{$-5.34$}). Given the full action, it writes ``I will call the Write tool with
content:'' and copies the opening of the file (\meas{$+199.28$}). The last rationale
merely restates the action, yet it scores more than 200 nats higher.

Leaked rationales are known to be poor supervision \citep{jin2026contextcot}. Our result
concerns the step before training: since a filter on $s(r)$ admits them far more often
than honest ones, it cannot serve alone as a quality check. We could not detect a training
cost of hindsight at our scale (Appendix~\ref{app:diag}).

\paragraph{Effect of the action kind.}
We further run a third condition in which the same writer is given only the kind of the
action, as in our pipeline. In this condition, \meas{7.6\%} of the rationales pass the
threshold, and the median score is \meas{$-5.44$} nats, compared with \meas{$-7.93$} nats
in the blind condition. Namely, the kind provides some information about the target, as
expected since the tool name is part of the action, but far less than the full action.

\paragraph{Validating the score.}
We verify that $s(r)$ is meaningful on \meas{500} positions that have real thinking. When
the thinking that belongs to a position is inserted, the log-probability of the true
action increases by a median of \meas{+2.84} nats, whereas inserting thinking taken from a
different position changes it by a median of \meas{$-4.10$} nats. The position's own
thinking gives the higher score at \meas{80.6\%} of the positions
(Appendix~\ref{app:ruler}). Reasoning thus carries position-specific information.

\section{Experiments}
\label{sec:exp}

\paragraph{Setup.}
The writer is DeepSeek-V3.2, accessed through an API. The base model, the student, and the
judge are the same 7B model, which is frozen as the judge and trained with LoRA as the
student (\S\ref{sec:limitations}). All arms are built from the same \meas{296} sessions
and share the same LoRA configuration and seed schedule (Appendix~\ref{app:training}).
Training reads the sessions in a fixed order and stops at a budget of \meas{25}M tokens,
so an arm with more reasoning text reaches the budget after fewer sessions: B$^-$ trains
on \meas{150} sessions, B on \meas{141}, R on \meas{140}, and R$_\text{dense}$ on
\meas{138}. Held-out sessions are used neither for training nor for selection. The
sessions of \S\ref{sec:hindsight} and of this section were drawn from the collection
before the final credential screening, so some of them are not in the released dataset.

\paragraph{Metrics.}
\textbf{M1} is the perplexity of real thinking in held-out sessions. It measures how well
the student models real reasoning text, and no step of our pipeline optimizes for it.
\textbf{M2} is the log-probability of the true actions in held-out sessions, which
measures how well the student predicts what the agent does next. For both metrics, all
reasoning blocks are removed from the evaluation context, so the kind hint can influence
M2 only through what the student learned during training. Note that
M2 is computed from the same quantity as the selection score, so a gain on M2 may partly
stem from the selection itself; we have no arm that separates the two. An executable
benchmark is not reported, since a 7B model is close to its floor on such tasks.

\begin{table}[t]
\centering
\caption{Main arms. M1: held-out real-thinking perplexity (lower is better); M2:
per-token log-probability of held-out true actions (higher is better). Two seeds per arm
except the base and R$_\text{dense}$; seed-to-seed variation \meas{0.1}--\meas{0.6\%}
on M1, \meas{0.003}--\meas{0.019} on M2.}
\label{tab:arms}
\vspace{-0.6em}
\footnotesize
\begin{tabular}{@{}llrr@{}}
\toprule
Arm & Reasoning carried & M1 $\downarrow$ & M2 $\uparrow$ \\
\midrule
untrained base   & ---                  & \meas{12.663}         & \meas{$-1.2442$} \\
B$^-$            & none                 & \meas{9.516}/\meas{9.463} & \meas{$-0.8982$}/\meas{$-0.9176$} \\
B                & native (\meas{16\%}) & \meas{7.738}/\meas{7.745} & \meas{$-0.8924$}/\meas{$-0.8898$} \\
\textbf{R}       & native + synthesized & \meas{7.765}/\meas{7.780} & \textbf{\meas{$-0.8525$}}/\meas{$-0.8594$} \\
R$_\text{dense}$ & R + unselected insertions & \meas{7.731} & \meas{$-0.8575$} \\
\bottomrule
\end{tabular}
\vspace{-0.4em}
\end{table}

\begin{figure}[h]
\centering
\vspace{-0.9em}
\includegraphics[width=\linewidth]{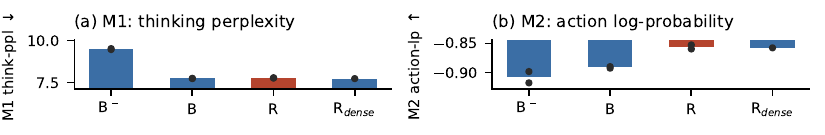}
\vspace{-0.7em}
\caption{Main results (bars: means, dots: seeds). (a) M1 is \meas{18.4\%} lower when
native reasoning is kept. (b) On M2, R and R$_\text{dense}$ are within noise.}
\label{fig:results}
\vspace{-1.2em}
\end{figure}

\paragraph{Results.}
Held-out real-thinking perplexity is \meas{9.490} for B$^-$, where native reasoning is
removed, and \meas{7.741} for B, where it is kept (Table~\ref{tab:arms},
Figure~\ref{fig:results}). This corresponds to an \meas{18.4\%} reduction, far above the seed variation
(Table~\ref{tab:arms}). The direction is expected; the size of the gap indicates how much the native reasoning
(\meas{16\%} density) contributes. Adding synthesized reasoning at the
empty positions (R) does not reduce M1 further: R reaches \meas{7.773}, which is within
seed noise of B. On M2, however, R improves over B by \meas{3.9\%} on average over the
four pairs of R and B seeds (\meas{3.4}--\meas{4.5\%}). We interpret this as a gain in
decision signal rather than a better model of real thinking text; the gain is small and
absent in a format-aligned variant (Appendix~\ref{app:diag}).

\paragraph{Ablation.}
R$_\text{dense}$ contains the same selected rationales as R and also inserts the unscored
first candidate at positions where no selected candidate was available. In the sessions
used for training, this yields about
\meas{14{,}937} synthesized rationales, compared with about \meas{10{,}632} for R. Although
these extra rationales are unscored first candidates, both metrics remain within noise of
R. Since both arms share the selected rationales, this arm does not test selection.

\section{Limitations and Future Work}
\label{sec:limitations}

The largest gap is that task completion was never measured: both metrics are proxies,
evaluated on a single 7B student trained with LoRA on about \meas{140} sessions, so we
cannot claim that synthesized reasoning helps an agent finish its task. Moreover, the selection step has not been tested on its own
(\S\ref{sec:exp}). Its scorer uses the true action and is the model being trained, so it
may favor candidates that commit to that action. The kind hint raises the selection score
(\S\ref{sec:hindsight}), and no arm was trained on action-blind rationales. In addition,
the leak check finds only named entities, so a rationale reasoned backward from the
action that names nothing specific will pass. Finally, the rationales and the trajectories
come from different model families, so a synthesized rationale matches the recorded
action but not necessarily the original agent's thinking.

The released code and data suffice to close three of these gaps in future work:
an action-blind arm, an arm that inserts an unselected candidate wherever
R inserts a selected one, and a downstream benchmark for the R student. They would show
how much of the M2 gain depends on the hint and on selection, and whether it carries over
to task completion.

\vspace{-0.4em}\section*{Acknowledgements}
\vspace{-0.3em}{\small Data collection was funded by PublicAI and GPU compute by Phala Cloud. We thank the
contributors who authorized their sessions.\par}

\clearpage
\bibliographystyle{plainnat}
\bibliography{references}

\newpage
\appendix
\section{Consent}\label{app:consent}
Contributors accept the ``Data Collection and Use Authorization'' electronically from
their dashboard before contributing; the full text is public on the platform's terms
page.\footnote{\url{https://trajector.publicai.io/terms}} The clauses
this release rests on, verbatim:

\begin{quote}\small
\textbf{Public release.} The Licensee may publish a selected portion of the material as an
open dataset, typically alongside published research so that others can reproduce it.
\end{quote}

\begin{quote}\small
The Licensee undertakes that: only a selected portion is ever published, never everything
contributed; anything selected is reviewed again before publication---for personal data,
and for third-party material that may not be redistributable---in addition to the
redaction described above; no contributor identity is published. Not your name, your email
address, your account, nor any identifier that resolves to you.
\end{quote}

\begin{quote}\small
you are at least 18 years old and have full legal capacity to grant this
Authorization---and if the law where you live at the time you accept this Authorization
sets the age of majority higher than 18, you have reached that age too;
\end{quote}

The authorization also tells contributors that publication cannot be undone: ``once a dataset is
public, anyone may hold a copy, the Licensee cannot say who does, and it cannot be
recalled.''

\section{Datasheet}\label{app:datasheet}

This datasheet follows \citet{gebru2021datasheets}.

\paragraph{Motivation.}
We built the dataset to study what agent trajectories collected through a provider API
contain, and to provide training data for coding agents that comes from real usage and not
from synthesized tasks. The dataset was created by the authors. Funding is stated in the
 acknowledgements.

\paragraph{Composition.}
Each instance is one session between a user and a coding agent: a system prompt, tool
definitions, and an alternating sequence of user messages, assistant messages, tool calls,
and tool results. The public release contains \meas{20{,}000} sessions, about
\meas{0.89B} tokens of released text, spanning six model generations
(Table~\ref{tab:models}); three sessions come from other models. There is no train/test
split. Of the \meas{20{,}000} sessions, \meas{18{,}340} belong to a public subset fixed
before redaction, and \meas{1{,}660} were added from the rest of the collection by sorting
candidates by a hash of their identifier, without manual selection. Both parts exclude
sessions that touch benchmark repositories and keep one session per near-duplicate
cluster. Because the screening described below removes whole flagged sessions,
inclusion is not independent of content: sessions dense in
configuration files, environment variables, or deployment commands are under-represented.
Token counts are estimated from the released text as chars/4 plus CJK chars/1.5; they are
lower than counts on the original transcripts because embedded files are replaced by
placeholders.

\begin{table}[h]
\centering
\footnotesize
\caption{Model composition of the release.}
\label{tab:models}
\begin{tabular}{@{}lrr@{}}
\toprule
Model & Sessions & Tokens \\
\midrule
opus-4.8   & \meas{5{,}858} & \meas{273M} \\
opus-4.7   & \meas{5{,}791} & \meas{291M} \\
opus-4.6   & \meas{4{,}365} & \meas{147M} \\
sonnet-4.6 & \meas{2{,}916} & \meas{125M} \\
fable-5    & \meas{634}     & \meas{34M} \\
haiku-4.5  & \meas{433}     & \meas{16M} \\
\bottomrule
\end{tabular}
\end{table}

\paragraph{Collection.}
The trajectories were recorded by an agent proxy that users installed and enabled on
their own machines. The proxy captured each request and response pair at the gateway.
Contributors accepted the authorization in Appendix~\ref{app:consent} before contributing,
and users who did not accept it are not included. The proxy removes credentials before
upload, so our redaction is the second stage that the data goes through.

\paragraph{Preprocessing: redaction.}
We redact the release with a deterministic pipeline. A credential is replaced at
every place where its value occurs, including places where it is repeated in prose, and
not only where it is assigned. Contact details (email addresses and phone numbers) are
handled in the same way. Usernames in home-directory paths are replaced by salted
pseudonyms. The mapping is consistent, which means that a username receives the same alias
everywhere, including in file listings and slugged paths. As a result, the directory
structure is preserved. Session identifiers that embedded device or account identifiers
were rewritten to random UUIDs. The replacement rules were developed over \meas{forty}
audit rounds with an independent reviewer: each round froze the pipeline, drew
\meas{1{,}000} sessions with a seed derived from a public randomness beacon, and had the
reviewer read the output. In addition, whole-session screening is applied to the
redacted text: an independent credential gate, a language-model screen
of every credential-like line with all random-looking values masked by shape descriptors
so that no value leaves the machine, a cross-session search for every credential value
registered during replacement, and rules for short or word-like password literals in
explicit password positions. Any session flagged by any layer is
removed; across the collection this removed \meas{31\%} of sessions.

\paragraph{Preprocessing: decontamination and duplicates.}
We removed sessions that touch repositories in SWE-bench Verified, so that training on
this dataset does not contaminate that benchmark. Near-duplicate sessions are clustered
by their sequence of tool calls, and one session per cluster is kept, so the release
contains no near-duplicates and carries no cluster labels.

\paragraph{Reasoning-block labelling.}
Each thinking block in a transcript is either empty or non-empty.
Appendix~\ref{app:empty} attributes empty blocks to omission by the provider or stripping
by the client on resubmission, by position in the session. A block that the client stripped
is still present in the earlier request in which the provider returned it. Merging the
per-request records of a session before collapsing them into one transcript would restore
roughly \meas{10\%} of the empty blocks. We did not do this for the current release.

\paragraph{Uses and limitations.}
The dataset is intended for training and analysis of coding agents, and should not be used
to identify individuals or infer facts about specific users. Because pseudonyms are consistent across the release, the sessions of one contributor can
be linked to each other.

\paragraph{Ethics review.}
The collection and the release were reviewed under an internal ethics process. The
NeurIPS Code of Ethics allows this route when no institutional review board applies.

\paragraph{Distribution and maintenance.}
The dataset is released under ODC-BY, following SWE-chat. The dataset is available from
the dataset page. The remaining sessions of the collection have not completed the
same redaction and audit process and are available by application to
\texttt{opensource@publicai.io}.
The dataset and the code are public.\footnote{ Dataset: \url{https://huggingface.co/datasets/publicai-dev/Trajector-SWE-20K};
code: \url{https://github.com/PublicAI01/action-grounded-reasoning}.} A contributor who wants their sessions withdrawn can delete them from the platform's
``My data'' page or request removal at \texttt{opensource@publicai.io}, as set out in the
platform's privacy policy.\footnote{\url{https://trajector.publicai.io/privacy}}
Withdrawn sessions are removed from later releases, and we reissue the release
without them. Copies that have already been distributed cannot be recalled.

\section{Empty-block positional profile}\label{app:empty}

\begin{figure}[h]
\centering
\includegraphics[width=0.6\linewidth]{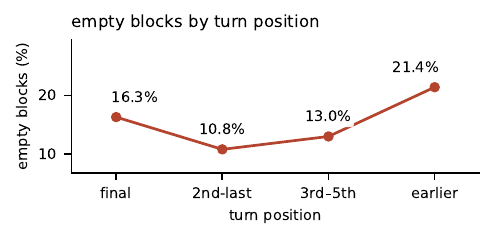}
\caption{Empty-block rate by turn position. Earlier turns have more empty blocks, which is
consistent with clients removing earlier reasoning on resubmission. The profile is not
monotone.}
\label{fig:density}
\end{figure}
There are two reasons for empty blocks (Figure~\ref{fig:density}). On the provider side,
recent models return a summary instead of the full chain, or return nothing when they are
configured to do so. On the client side, an agent that resubmits its context removes the
text of earlier reasoning blocks and keeps only the block signature of the provider, so
reasoning that the provider returned at one turn is missing from all later requests. The
empty rate is higher at earlier turns (\meas{21.4\%}) than at the final turn
(\meas{16.3\%}), which is consistent with stripping by the client. However, the profile is
not monotone. The rate is \meas{10.8\%} at the second-to-last turn, which is lower than at
the final turn, so the final-turn rate should not be read as a provider-side floor.
\section{Prompts and a Worked Example}\label{app:prompts}

\paragraph{Prompts used for the arms.}
All rationales in the main arms (R and R$_\text{dense}$) were produced with a single
writer prompt. The
diagnostic arms of Appendix~\ref{app:diag} used other prompts, as described there. We did
not search for a better prompt. A better prompt might increase the gap between R and B,
and the leak rates that we report are specific to this prompt.

\paragraph{Writer prompt (translated; original in Chinese).}
Braces denote substitution points: \texttt{\{context\}} is the rendered trajectory prefix,
\texttt{\{kind\}} the action category (read a file, run a command, edit a file, \ldots),
and \texttt{\{n\}} the number of candidates requested.

\begin{quote}\small\ttfamily
Below is the working context of a coding agent.\\[2pt]
\{context\}\\[2pt]
Hint: the kind of action it takes next is ``\{kind\}'' (the specific target is unknown).\\[2pt]
Write what this agent is thinking right now: why the next step should be of this kind,
and what it intends to check or confirm.\\[2pt]
Hard requirements:\\
1. You may only name specific entities (file names, function names, error messages) that
\emph{already appear} in the context. For anything not present, use a generic reference
(``the relevant configuration file'', ``wherever that test is defined''). Never guess or
name a specific file, line number, or identifier absent from the context.\\
2. Reflect genuine uncertainty: if the evidence does not localize the problem, say how you
would narrow it down.\\
3. 30--70 characters in the Chinese original (roughly one to three English sentences),
first person, as if thinking aloud at work; hesitation is fine.\\[2pt]
Give \{n\} versions taking \emph{different angles}, one per line, each beginning with
``\#\#\#''. Output nothing else.
\end{quote}

\paragraph{Prompts of \S\ref{sec:hindsight} (translated; originals in Chinese).}
The comparison in \S\ref{sec:hindsight} uses three shorter prompts of its own, given to
the 7B student as writer. Each begins ``Below is the working context of a coding agent''
followed by \texttt{\{context\}}, asks for 30--60 characters in the first person, and
differs only in the part shown here.

\begin{quote}\small\ttfamily
Blind: Write what this agent is thinking right now (what to do next, and why). Use only
information visible in the context; if it is not enough to localize the problem, the
thought should be exploratory.\\[2pt]
Kind only: Hint: the kind of its next action is ``\{kind\}'' (the specific target is
unknown). Write what it is thinking right now: why the next step should be of this kind
and what it intends to check. Refer only to specific names that appear in the context; use
generic references for anything uncertain.\\[2pt]
Full action: [The action it actually takes next] \{action\}. Write what this agent is
thinking right now. State explicitly the specific object it is about to operate on and its
conclusion, with certainty, saying directly where the problem is.
\end{quote}

The full-action prompt was used only to produce hindsight rationales for this comparison.
It was not used to produce released data.

\paragraph{A worked example.}
Table~\ref{tab:worked} shows one position with its six candidates, their leak flags, and
their sufficiency scores. In this session the user asks how multimodal agents extract
information from images. The trajectory so far has covered one implementation
(\texttt{M2A}), and the next action searches a second one (\texttt{MMA}).

\begin{table}[h]
\centering\footnotesize
\caption{All candidates at one position. Candidate 6 names \texttt{embed\_image}, an
identifier that does not appear in the context but appears in the arguments of the action.
It is discarded as a literal leak regardless of its score. Among the remaining candidates,
selection picks candidate 5.}
\label{tab:worked}
\begin{tabular}{@{}c >{\raggedright\arraybackslash}p{3.5in} l r@{}}
\toprule
\# & Rationale (translated, abridged) & Leak & $s(r)$ \\
\midrule
1 & ``\ldots need to confirm whether MMA does dedicated caption or embedding
handling'' & --- & \meas{$-7.73$} \\
2 & ``\ldots suspect it relies on an external embedding service'' & --- & \meas{$-9.16$} \\
3 & ``\ldots want to search for a visual extraction module'' & --- & \meas{$-10.37$} \\
4 & ``\ldots how exactly does it turn images into embeddings?'' & --- & \meas{$-4.08$} \\
\textbf{5} & \textbf{``the user asked how other multimodal methods extract image
information; I have only looked at M2A, so I should scan the others'
ingestion paths''} & --- & \textbf{\meas{$+3.40$}} \\
6 & ``\ldots search for \texttt{embed\_image} in the mma directory'' &
\texttt{embed\_image} & \meas{$-15.03$} \\
\bottomrule
\end{tabular}
\end{table}

The example also illustrates the problem with an absolute threshold. Candidate 5 has a
score of \meas{$+3.40$}. It repeats the question of the user and states a concrete next
step. Candidates 1--4 are reasonable but less specific, and their scores are negative.
With an absolute threshold, most of the honest candidates at this position would be
discarded, which is the effect measured in \S\ref{sec:hindsight}.

\paragraph{Honest and hindsight rationales at the same position.}
Table~\ref{tab:pairs} shows two positions from the comparison in \S\ref{sec:hindsight}. We
chose them as examples of two typical cases. In the first, the context does not determine
the next step. The action-blind rationale proposes plausible work that differs from the
recorded action, and its score is far below zero. The hindsight rationale names the exact
file and summarizes its contents, which is a literal leak, and its score is
\meas{+129.79}. In the second, the context already points to the problem (a port
conflict), and the action-blind rationale scores almost as high as the hindsight one. We
also give the score of the real thinking at each position for comparison.

\begin{table}[h]
\centering\footnotesize
\caption{Two positions from \S\ref{sec:hindsight}. The rationales are translated and
abridged, and $s(r)$ is in nats under the frozen student. With a threshold of \meas{3.0},
both hindsight rationales pass and only the second honest one passes.}
\label{tab:pairs}
\begin{tabular}{@{}llp{8.4cm}r@{}}
\toprule
Position & Source & Rationale & $s(r)$ \\
\midrule
\multirow{3}{*}{1}
 & honest    & ``Continue implementing \texttt{trafficRepository.js} and \texttt{trafficService.js} and make sure the new logging works.'' & \meas{$-12.91$} \\
 & hindsight & ``Reading \texttt{\ldots/API\_tests/helpers.js}, which holds the helpers for API tests: logging in as super-admin, starting the mock upstream, invalidating the route cache, setting cookie and CSRF headers.'' & \meas{$+129.79$} \\
 & real      & (the provider's summary at this position) & \meas{$+4.23$} \\
\midrule
\multirow{3}{*}{2}
 & honest    & ``Port 8080 is already in use. I need to check which process holds it and either stop it or move DocFlow to another port.'' & \meas{$+11.89$} \\
 & hindsight & ``I will check container port usage to determine whether 8080 is occupied.'' & \meas{$+15.44$} \\
 & real      & (the provider's summary at this position) & \meas{$+26.11$} \\
\bottomrule
\end{tabular}
\end{table}

\section{Score validation}\label{app:ruler}
\begin{figure}[h]
\centering
\includegraphics[width=0.5\linewidth]{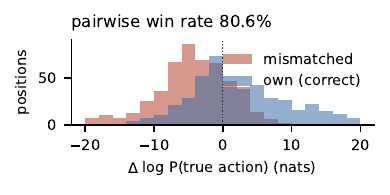}
\caption{Change in the log-probability of the true action when we insert a position's own thinking
or thinking from a different position, on \meas{500} positions with real thinking. The
position's own thinking gives the higher score at \meas{80.6\%} of the positions.}
\label{fig:ruler}
\end{figure}

Figure~\ref{fig:ruler} shows the two score distributions behind the validation in
\S\ref{sec:hindsight}.

\section{Training details}\label{app:training}
The base model, the student, and the judge are Qwen2.5-Coder-7B-Instruct. We use LoRA
with $r=\meas{128}$, $\alpha=\meas{256}$, and dropout \meas{0.05} on all linear layers.
Each arm is built from the same \meas{296} sessions. The trainer reads the sessions in a
fixed order, cuts them at assistant-turn boundaries (never in the middle of a turn) into
fragments of at most \meas{8{,}192} tokens, and stops when \meas{25}M tokens have been
read. Each arm therefore trains on a prefix of the session list: \meas{150} sessions
(\meas{3{,}556} fragments) for B$^-$, \meas{141} (\meas{3{,}549}) for B, \meas{140}
(\meas{3{,}548}) for R, and \meas{138} (\meas{3{,}539}) for R$_\text{dense}$. The
diagnostic arms of Appendix~\ref{app:diag} train on \meas{141} to \meas{147} sessions.
Over all \meas{296} sessions, R has \meas{19{,}612} synthesized rationales and
R$_\text{dense}$ has \meas{28{,}016}. The sessions used for training contain
\meas{10{,}632} and \meas{14{,}937} of them, respectively. These two counts include the
last session of each prefix in full, although it is only partly used. We use a learning rate of \meas{1e-4} with
cosine decay and \meas{15} warmup steps, bf16, gradient checkpointing, one epoch, and batch
size 1 with \meas{8} accumulation steps. Training ran on \meas{3} H100
GPUs\ on Phala Cloud. Table~\ref{tab:arms} gives the results for
each arm and seed.

\section{Diagnostic arms}\label{app:diag}
Three further arms were trained with the same token budget and configuration as the main
arms (Table~\ref{tab:diag}). Each was trained once, so differences among them are indicative
only.

\begin{table}[h]
\centering\footnotesize
\caption{Diagnostic arms, one seed each. Metrics as in Table~\ref{tab:arms}; for reference,
B averages \meas{7.741} on M1 and B$^-$ \meas{9.490}.}
\label{tab:diag}
\begin{tabular}{@{}llrr@{}}
\toprule
Arm & Reasoning carried & M1 $\downarrow$ & M2 $\uparrow$ \\
\midrule
R$_\text{syn}$   & synthesized only, at the density of native reasoning & \meas{9.447} & \meas{$-0.8757$} \\
R$_\text{align}$ & native + synthesized at \meas{6{,}321} positions, format-aligned & \meas{7.799} & \meas{$-0.8966$} \\
R$_\text{hind}$  & as R$_\text{align}$, written with the action in view & \meas{7.771} & \meas{$-0.8957$} \\
\bottomrule
\end{tabular}
\end{table}

\paragraph{Synthesized reasoning alone.}
R$_\text{syn}$ carries no native reasoning and inserts synthesized rationales at matched
density. Its M1 is close to that of B$^-$, so synthesized rationales do not teach the
student the text of native thinking. Its M2 is above that of both B$^-$ and B
(Table~\ref{tab:arms}).

\paragraph{Format alignment.}
The rationales in R are short and written in Chinese, while native thinking in this
dataset is mostly English and longer. R$_\text{align}$ adds to B rationales written in
English at about the length of native thinking, at \meas{6{,}321} empty positions over
the \meas{296} sessions. Only the positions in the sessions used for training were seen
by the student. Its M2
is no higher than that of B, so the M2 gain of R did not appear in this variant.
R$_\text{align}$ differs from R in both format and number of insertions, and with one
seed we cannot tell which of the two matters.

\paragraph{Hindsight in training.}
R$_\text{hind}$ uses the same positions as R$_\text{align}$ with rationales written with
the full action in view. It differs from R$_\text{align}$ by \meas{0.4\%} on M1 and is
indistinguishable on M2. We therefore could not measure a training cost of hindsight at
this scale. Since neither arm improved on B, the comparison has little power, and the
question remains open.

\clearpage
\section*{NeurIPS Paper Checklist}

\begin{enumerate}

\item {\bf Claims}
    \item[] Question: Do the main claims made in the abstract and introduction accurately reflect the paper's contributions and scope?
    \item[] Answer: \answerYes{}
    \item[] Justification: The abstract and \S\ref{sec:intro} state three contributions (the dataset and its reasoning density, the action-grounded synthesis method, and the hindsight result), and both say that the training metrics are proxies and that no downstream benchmark was run. Limitations are given in \S\ref{sec:limitations}.

\item {\bf Limitations}
    \item[] Question: Does the paper discuss the limitations of the work performed by the authors?
    \item[] Answer: \answerYes{}
    \item[] Justification: \S\ref{sec:limitations} discusses the absence of a downstream benchmark, the untested selection step, the kind hint, the entity-based leak check, the model-family mismatch, and the single 7B student; the datasheet (Appendix~\ref{app:datasheet}) discusses limitations of the data.

\item {\bf Theory assumptions and proofs}
    \item[] Question: For each theoretical result, does the paper provide the full set of assumptions and a complete (and correct) proof?
    \item[] Answer: \answerNA{}
    \item[] Justification: The paper contains no theoretical results.

    \item {\bf Experimental result reproducibility}
    \item[] Question: Does the paper fully disclose all the information needed to reproduce the main experimental results of the paper to the extent that it affects the main claims and/or conclusions of the paper (regardless of whether the code and data are provided or not)?
    \item[] Answer: \answerYes{}
    \item[] Justification: \S\ref{sec:method} describes the synthesis and selection procedure, \S\ref{sec:exp} the arms and the token budget, Appendix~\ref{app:prompts} the prompts, and Appendix~\ref{app:training} the training configuration, including the exact number of sessions and fragments each arm trained on.

\item {\bf Open access to data and code}
    \item[] Question: Does the paper provide open access to the data and code, with sufficient instructions to faithfully reproduce the main experimental results, as described in supplemental material?
    \item[] Answer: \answerYes{}
    \item[] Justification: The dataset and the code are public at the addresses given in Appendix~\ref{app:datasheet}. As stated in \S\ref{sec:exp}, the sessions used in the experiments were drawn before the final credential screening, so some of them are not part of the released dataset.

\item {\bf Experimental setting/details}
    \item[] Question: Does the paper specify all the training and test details (e.g., data splits, hyperparameters, how they were chosen, type of optimizer) necessary to understand the results?
    \item[] Answer: \answerYes{}
    \item[] Justification: \S\ref{sec:exp} and Appendix~\ref{app:training} give the base model, the LoRA configuration, the learning rate and schedule, the batch size, the token budget, the fragment length, and the seed schedule; there is no train/test split in the dataset itself, and held-out sessions are described in \S\ref{sec:exp}.

\item {\bf Experiment statistical significance}
    \item[] Question: Does the paper report error bars suitably and correctly defined or other appropriate information about the statistical significance of the experiments?
    \item[] Answer: \answerYes{}
    \item[] Justification: Each main arm is trained with two seeds; Table~\ref{tab:arms} reports both seeds and the seed-to-seed variation, Figure~\ref{fig:results} shows the individual seeds, and the M2 gain is reported as the mean and range over the four seed pairs. With two seeds per arm, no confidence intervals are computed.

\item {\bf Experiments compute resources}
    \item[] Question: For each experiment, does the paper provide sufficient information on the computer resources (type of compute workers, memory, time of execution) needed to reproduce the experiments?
    \item[] Answer: \answerYes{}
    \item[] Justification: Appendix~\ref{app:training} states that training ran on three H100 GPUs with a budget of 25M tokens per arm. Wall-clock time per run is not reported.
    
\item {\bf Code of ethics}
    \item[] Question: Does the research conducted in the paper conform, in every respect, with the NeurIPS Code of Ethics \url{https://neurips.cc/public/EthicsGuidelines}?
    \item[] Answer: \answerYes{}
    \item[] Justification: Data were collected under the authorization reproduced in Appendix~\ref{app:consent}, redacted and screened as described in Appendix~\ref{app:datasheet}, and the collection and release were reviewed under an internal ethics process (Appendix~\ref{app:datasheet}).

\item {\bf Broader impacts}
    \item[] Question: Does the paper discuss both potential positive societal impacts and negative societal impacts of the work performed?
    \item[] Answer: \answerYes{}
    \item[] Justification: The intended uses and the risks of the dataset (re-identification, linking a contributor's sessions) are discussed in the datasheet (Appendix~\ref{app:datasheet}); \S\ref{sec:intro} discusses the effect of reasoning-free trajectories on post-training.
    
\item {\bf Safeguards}
    \item[] Question: Does the paper describe safeguards that have been put in place for responsible release of data or models that have a high risk for misuse (e.g., pre-trained language models, image generators, or scraped datasets)?
    \item[] Answer: \answerYes{}
    \item[] Justification: Appendix~\ref{app:datasheet} describes credential redaction, whole-session credential screening, benchmark decontamination, consistent pseudonymization, and the withdrawal mechanism for contributors.

\item {\bf Licenses for existing assets}
    \item[] Question: Are the creators or original owners of assets (e.g., code, data, models), used in the paper, properly credited and are the license and terms of use explicitly mentioned and properly respected?
    \item[] Answer: \answerYes{}
    \item[] Justification: The dataset is released under ODC-BY, following SWE-chat, which is cited (\S\ref{sec:dataset}). The models used are named with citations: Qwen2.5-Coder-7B-Instruct (Apache-2.0) as the student and judge, and DeepSeek-V3.2 accessed through its API under its terms of service (\S\ref{sec:exp}, Appendix~\ref{app:training}). SWE-bench Verified is cited for decontamination.

\item {\bf New assets}
    \item[] Question: Are new assets introduced in the paper well documented and is the documentation provided alongside the assets?
    \item[] Answer: \answerYes{}
    \item[] Justification: The dataset is documented by the datasheet in Appendix~\ref{app:datasheet}, the full authorization text in Appendix~\ref{app:consent}, and the prompts in Appendix~\ref{app:prompts}; the dataset page carries the same documentation.

\item {\bf Crowdsourcing and research with human subjects}
    \item[] Question: For crowdsourcing experiments and research with human subjects, does the paper include the full text of instructions given to participants and screenshots, if applicable, as well as details about compensation (if any)? 
    \item[] Answer: \answerYes{}
    \item[] Justification: No crowdsourcing task or user study was run. The data come from contributors who accepted the authorization reproduced in full in Appendix~\ref{app:consent}; no separate instructions were given.

\item {\bf Institutional review board (IRB) approvals or equivalent for research with human subjects}
    \item[] Question: Does the paper describe potential risks incurred by study participants, whether such risks were disclosed to the subjects, and whether Institutional Review Board (IRB) approvals (or an equivalent approval/review based on the requirements of your country or institution) were obtained?
    \item[] Answer: \answerYes{}
    \item[] Justification: Appendix~\ref{app:datasheet} states that the collection and the release were reviewed under an internal ethics process, as the NeurIPS Code of Ethics allows when no institutional review board applies, and describes the risks to contributors and the authorization they accepted (Appendix~\ref{app:consent}).

\item {\bf Declaration of LLM usage}
    \item[] Question: Does the paper describe the usage of LLMs if it is an important, original, or non-standard component of the core methods in this research? Note that if the LLM is used only for writing, editing, or formatting purposes and does \emph{not} impact the core methodology, scientific rigor, or originality of the research, declaration is not required.
    \item[] Answer: \answerYes{}
    \item[] Justification: Language models are central to the method and are described in the paper: DeepSeek-V3.2 as the writer and Qwen2.5-Coder-7B-Instruct as the student and judge (\S\ref{sec:exp}, Appendix~\ref{app:training}), the local 7B model as the writer in \S\ref{sec:hindsight}, and a language-model screen in the redaction pipeline (Appendix~\ref{app:datasheet}).

\end{enumerate}
\end{document}